\documentclass[journal]{IEEEtran}

\usepackage{amsmath,amssymb,amsfonts}
\usepackage{graphicx}
\usepackage{booktabs}
\usepackage{multirow}
\usepackage{algorithm}
\usepackage{algorithmic}
\usepackage{xcolor}
\usepackage{cite}
\usepackage{url}
\usepackage{hyperref}

\newcommand{\paperfig}[3]{\IfFileExists{figures/#1.pdf}%
{\includegraphics[width=#2]{figures/#1.pdf}}%
{\framebox[#2]{\parbox{0.9\linewidth}{\centering\vspace{#3}%
\textit{Placeholder: figures/#1.pdf --- generate with
\texttt{figures.py}}\vspace{#3}}}}}

\begin{document}

\title{ Fairness-Auditable Lightweight Emotion GraphNet for Real-Time Affective Human-Robot Interaction}

\author{\parbox{16cm}{\centering
    {\large Alam Noor$^{\Phi,\Psi}$, Mohamed Daoudi$^{\ddag,\P}$, and Muhammad Ali Farooq$^{\star}$ }\\
    {\normalsize
    $^\Phi$ CISTER Research Center, Porto, Portugal\\
    $^\Psi$ Faculty of Engineering University of Porto, Portugal\\
    $^\ddag$ Univ. Lille, CNRS, Centrale Lille, UMR 9189 CRIStAL, Lille, F-59000, France \\
    $^\P$IMT Nord Europe, Institut Mines-Télécom, Univ. Lille, Centre for Digital Systems, F-59000 Lille, France} \\
    $^\star$ C3I Lab, School of Engineering, University of Galway, H91TK33, Galway, Ireland
    }
    \thanks{This work was not supported by any organization}% <-this % stops a space
}

\markboth{}%
{Author \MakeLowercase{\textit{et al.}}: EmoGraphNet}

\maketitle

\begin{abstract}
Can real-time facial expression recognition (FER) run on a lightweight graph-based model while explicitly \emph{measuring and mitigating} demographic performance disparities? FER models for affective human--robot interaction (HRI) are typically large, resolution-hungry, and demographically unaudited. We answer affirmatively with EmoGraphNet. Its building blocks are a landmark-graph GATv2 backbone, dataset bias metrics (ENS, SEI, Cram\'er's $V$, Ducher's $Z$), and group-balanced resampling, each build on prior work; our contribution is their \emph{integration} into one deployable system that closes the measure$\rightarrow$mitigate loop, and the experimental finding that this integration improves fairness and accuracy \emph{together}. A face becomes a 68-node Delaunay landmark graph processed by GATv2 blocks and a multi-scale fusion readout; at \textbf{0.19}--\textbf{0.73}\,M parameters and \textbf{37.7}\,M FLOPs it runs end-to-end in \textbf{12}--\textbf{16}\,ms ($>$60\,fps), an $8$--$230\times$ parameter reduction over CNN/Transformer baselines. A demographic bias audit is embedded in training and reported as a per-group reliability artifact. Feeding it back into an intersectional group-balanced sampler is our key result: on FERPlus (EmoGraphNet-L, reweighting exponent $\alpha{=}0.25$) overall accuracy \emph{rises} from \textbf{72.12}\% to \textbf{74.39}\% while the apparent-age accuracy gap is halved (\textbf{21.98}$\rightarrow$\textbf{10.78} points) and apparent gender reaches near-parity, gaining accuracy and fairness together, at a measured cost in macro (balanced) accuracy (\textbf{64.22}$\rightarrow$\textbf{58.95}\%). The deployed class-balanced model attains \textbf{57.5}\%, \textbf{71.9}\%, and \textbf{58.1}\% overall accuracy on FER2013, FERPlus, and AffectNet-7, and is integrated in an affective robotic-arm case study a complete, auditable, fairness-aware affective HRI system. The code is available at
\url{https://github.com/Alamnoor/EmoGraphNet}.
\end{abstract}

\begin{IEEEkeywords}
Affective computing, AI fairness, demographic bias, facial expression
recognition, graph neural networks, human--robot interaction.
\end{IEEEkeywords}

\IEEEpeerreviewmaketitle

% =========================================================================
\section{Introduction}
% =========================================================================
\IEEEPARstart{E}{motions} are a primary channel of nonverbal communication in human--robot interaction (HRI). A robot that perceives the affective state of its human partner can modulate its behavior for example its speed, proximity, or dialogue in a socially appropriate manner, improving both safety and user experience. Facial Expression Recognition (FER), the task of inferring emotional state from facial images, is the most widely used perceptual entry point for such affective robots \cite{10991960, 9684685, 10419057, 11029040}. Crucially, a robot's perception module must run on-device and in real time, and because it acts on people must be demographically accountable. These deployment constraints, not benchmark accuracy alone, should drive FER design for HRI; yet the FER literature is optimized almost entirely for accuracy, producing ever-larger models whose demographic behavior is never measured \cite{11551362,11402899, 11519516,11367705}. In this paper, we target the deployment constraints directly instead of accuracy improvement. 

However, before deep system model of deployment constraints, we study two largely independent research threads have recently matured. The first concerns efficient architectures for FER. Transformer-based models such as EmoFormer \cite{10991960} exploit efficient self-attention over image patches and fuse multi-scale feature maps by element-wise re-weighting of landmark-sensitive features, reaching improved accuracy with real-time inference budgets. However, patch-based attention still operates on a dense pixel grid: the model must learn that expression information concentrates around a sparse set of facial landmarks (eyes, brows, nose, mouth), spending parameters and computation to rediscover facial topology in every forward pass.

The second concerns is demographic bias in the FER. Dominguez-Catena
\emph{et al.} \cite{10420507} systematically reviewed metrics for dataset demographic bias distinguishing representational bias (unequal presence of demographic groups) from stereotypical bias (association between demographic groups
and target classes) and showed, in a case study of twenty FER datasets, that no available FER dataset is free of demographic bias. Because deep models are known to absorb and even amplify dataset bias, an affective robot trained on such data risks systematically misreading, and therefore mistreating, users from under-represented groups. Yet bias measurement is typically performed post hoc and outside the model-development loop.

In this paper, we unify both the challenges into a single system model. Our key observation is that a graph representation of the face is the natural meeting point: facial landmarks are exactly the structures that (i) carry expression information, motivating landmark-graph GNNs \cite{11099391} as a parameter-efficient inductive bias, and (ii) encode the apparent demographic attributes (facial geometry, skin appearance) that
make FER susceptible to demographic bias, motivating a built-in audit. Concretely, we propose a hierarchy of emotions graph attention blocks called EmoGraphNet that operating on a landmark graph to retain the element-wise fusion principle in graph readout space with the bias metric toolbox of \cite{10420507}. The hierarchy of graph attention blocks encodes successfully demographic attributes and avoid the demographic bias in the FER.

The main contributions of this work are as following:
\begin{enumerate}
  \item \textbf{An extreme-efficiency landmark-graph model for FER.} The propose EmoGraphNet converts a face into a 68-node Delaunay landmark graph and processes it with stacked residual GATv2 blocks and a multi-scale fusion readout. Operating on landmark geometry rather than a dense pixel grid makes its cost independent of input resolution, yielding a \textbf{0.19}--\textbf{0.73}\,M-parameter, \textbf{37.7}\,M-FLOP model an $8$--$230\times$ parameter reduction over representative CNN and transformer FER models that runs end-to-end at $>$60\,fps, making it directly deployable on embedded affective robots. The multi-scale fusion readout adapts EmoFormer's element-wise feature re-weighting into graph-readout space; we present the architecture as a compact, efficient backbone rather than a source of architectural novelty, and quantify each component's contribution in an ablation across all three datasets (Table~\ref{tab:ablation}).
  \item \textbf{The FER system with a built-in demographic bias audit.} We study representational (ENS, SEI) and stereotypical (Cram\'er's $\phi_C$, Ducher's Z) as metrics for dataset demographic bias that are measured on the training data, drive a class-balanced sampler, and turn per-group reliability into a reported deployment artifact something no prior FER method provides. Going beyond measurement, an audit-driven group-balanced sampler measurably reduces the demographic accuracy gaps it surfaces---halving the apparent-age gap and reaching near gender parity on FERPlus while improving overall accuracy (Table~\ref{tab:demomitig})---closing the audit$\rightarrow$mitigation loop that is this paper's central methodological contribution.
  \item \textbf{A concrete, actionable bias finding.} The study reveals that the rare disgust class is drawn almost entirely from
  apparent-White faces (Ducher's $Z=\textbf{-1.0}$ for Indian and Southeast Asian groups), mechanistically explaining a demographic performance gap; our sampler then rescues disgust recall from \textbf{0}\% to
  \textbf{47}--\textbf{61}\% while improving overall and balanced accuracy.
  \item \textbf{Extensive evaluation and an affective robot deployment.}
  We evaluate accuracy, balanced accuracy, efficiency, and per-group fairness for three model sizes across FER2013, FERPlus, and
  AffectNet-7, and integrate the model in a real-time robot system speed-control loop with a per-group reliability report a complete, auditable, fairness-aware affective HRI system.
\end{enumerate}

The remainder of the article is organized as follows. Section~\ref{sec:related} reviews related work of FER, GNNs, demographic bias and affective human--robot interactions for facial expression.
Section~\ref{sec:method} presents the proposed EmoGraphNet system model and the
fairness-aware protocol for realtime affective human--robot interactions. Section~\ref{sec:experiments} introduces the
experimental setup, and Section~\ref{sec:results} represents results and discusses of the paper. Section~\ref{sec:conclusion} concludes the paper.

% =========================================================================
\section{Related Work}\label{sec:related}
% =========================================================================

\subsection{Facial Expression Recognition}
Classical FER relied on hand-crafted algorithms such as Local Binary Patterns (LBP) and Histogram of Oriented Gradients (HOG), deep CNNs (VGG, ResNet) later became the dominant backbones, often
augmented with attention mechanisms to focus on discriminative facial regions \cite{10991960, 9585378}. Residual masking approaches embed segmentation-style masks inside residual networks to increase
pixel-level attention to landmarks. Transformer-based FER \cite{10991960, 10814686, 10744555, 9944080}, from ViT variants to the efficient Mix Transformer used in EmoFormer, captures long-range dependencies between patches and defines the accuracy efficiency models. Moreover, EmoFormer's central finding is a fusion block that concatenates multi-scale feature maps and element-wise multiplies the deepest map by the fused representation, effectively re-weighting landmark-sensitive features. While our proposed model retains this fusion principle but changes the
substrate from a dense patch grid to a sparse landmark graph to reduce the computational complexity.

\subsection{Graph Neural Networks for Faces}
GNNs generalize convolution to irregular domains and are a natural fit for landmark-structured data. Graph attention networks (GAT) and their
improved variant GATv2 \cite{brody2022how} learn anisotropic, data-dependent edge weights, mirroring the role of self-attention in
transformers \cite{NIPS2017_3f5ee243} but restricted to the graph neighborhood, which yields a strong locality prior at a fraction of the computational cost. Landmark-graph FER has become an active area: recent work embeds
facial-attribute relations in graphs  \cite{sharma2025expgraphconnectionslearnfacial}, learns landmark-region embeddings
\cite{11045217}, builds adaptive graph convolutions over 68-landmark graphs \cite{10683688}, adds spectral/transformer
components \cite{Jin2024}, and models fine-grained relations in dynamic space time graphs for video FER \cite{10844531}. These works confirm the promise of the graph substrate but optimize
solely for accuracy; here we design a hierarchical GATv2 architecture for static-image FER with an explicit multi-scale fusion readout, and unlike any prior landmark-GNN work study it jointly with an integrated demographic fairness audit and an efficiency-first, real-time HRI deployment.

\subsection{Demographic Bias in FER}
Bias has been studied in commercial and research FER systems across age, gender, and race; recent audits confirm that the advanced foundation and vision models such as ViT, CLIP, and GPT-4o-mini exhibit the highest bias precisely where they are most accurate \cite{hosseini2026facesfairnessexaminingbias}.
Dominguez-Catena \emph{et al.}
\cite{10420507} provide a taxonomy of dataset
demographic bias metrics: representational bias, decomposed into richness, evenness, and dominance and measured with ecology-derived diversity indices (Richness $R$, Shannon Evenness Index (SEI), Effective Number of Species (ENS), Berger--Parker, Simpson); and stereotypical
bias, measured globally with association statistics (Cram\'er's $\phi_C$, Tschuprow's T, Theil's U, NMI) and locally with NPMI and Ducher's Z; a companion study shows representational and stereotypical gender bias are distinct and must be treated separately \cite{Dominguez-Catena2025}. Their FER case study across twenty datasets studied with ENS and SEI for representational bias, $\phi_C$ for global stereotypical
bias, and Z for local stereotypical bias, and finds laboratory datasets strongly representationally biased while in-the-wild datasets trade representational for stereotypical bias. Because subject demographics
are unavailable in most FER datasets, they use FairFace \cite{9423296} to obtain proxy labels for apparent age, gender, and race a practice we adopt. Our contribution relative to move these metrics from a stand-alone audit into the training loop and the deployment of an HRI system.

\subsection{Affective Human--Robot Interaction}
Emotion-aware robots have been used to mitigate driver sleepiness, to assist older adults, and to modulate collaborative manipulators \cite{10836893}. As
EmoFormer demonstrated a robotic arm whose
speed adapts to the valence of the user's expression (fast for happy/neutral, slow for negative emotions, stop when no face is
present) and validated the design with a six-subject user study. We propose this control scheme by replacing the perception module with EmoGraphNet and adding a per-group reliability
report so that integrators can assess for whom the affective behavior is reliable.
% =========================================================================
\section{Methodology}\label{sec:method}
% =========================================================================
In this section, we explain the EmoGraphNet proposed system model. We first state the
learning problem and notation (Section~\ref{sec:problem}) to introduce the inference latency and model size for HRI over between the group performance disparity, then derive each stage of the pipeline landmark-graph construction
(Section~\ref{sec:graph}) for the nodes and edges of the graph. After that the EmoGraphNet classifier and its training
objective is explained in the (Section~\ref{sec:arch}) and its computational complexity analysis is in 
(Section~\ref{sec:complexity}). The demographic bias audit is in
(Section~\ref{sec:audit}) for the unequal group presence and its global stereotypical bias. While the bias-aware sampling strategy with its
statistical justification is in (Section~\ref{sec:biastraining}). The
fairness evaluation protocol is in (Section~\ref{sec:fairprotocol}) for the maximum accuracy gap and demographic parity style disparity. The supplementary material summarizes the notation used throughout the paper.
% the
% robotic integration (Section~\ref{sec:robot}). Fig.~\ref{fig:system}
% sketches the overall architecture; 

% \begin{figure*}[!t]
% \centering
% \includegraphics[width=\textwidth]{figures/system_model.pdf}
% \caption{EmoGraphNet fairness-aware affective HRI system model: real-time
% pipeline (camera to robot) with an offline fairness audit branch.}
% \label{fig:system}
% \end{figure*}

% Table of notation (Summary of notation) moved to supplementary material (Table S1).

\subsection{Problem Formulation}\label{sec:problem}
Let $\mathcal{D} = \{(I_n, y_n)\}_{n=1}^{n_{\mathrm{tr}}}$ be a training
set of face images $I_n$ with emotion labels
$y_n \in Y = \{1, \dots, K\}$. In addition, every sample carries a vector of \emph{demographic component} labels $\mathbf{g}_n = (g_n^{\mathrm{age}}, g_n^{\mathrm{gender}},
g_n^{\mathrm{race}})$, where each component $D$ takes values in a finite group set $G_D$. Because self-reported demographics are unavailable in public FER datasets, $\mathbf{g}_n$ are apparent
proxy labels predicted by an auxiliary classifier;
% (Section~\ref{sec:audit}); 
all fairness statements in this study are therefore statements about apparent, not self-identified, attributes. The goal is to learn a classifier $f_\theta : I \mapsto \hat{y} \in Y$ that maximizes expected accuracy
$\mathbb{E}\,[\mathbf{1}\{f_\theta(I) = y\}]$ under a real-time
constraint on inference latency and model size (HRI deployment), and minimizes the between-group performance disparity as given in (\ref{eq:gap});
\begin{equation}
\begin{aligned}
\Delta A_D(f_\theta)
&= \max_{g \in G_D} A_g
   - \min_{g \in G_D} A_g, \\
A_g
&= \mathbb{E}\!\left[
\mathbf{1}\{f_\theta(I)=y\}\mid g
\right],
\end{aligned}
\label{eq:gap}
\end{equation}
while for every demographic component $D$, subject to a bounded loss in overall accuracy. Rather than adding a differentiable fairness regularizer which
requires reliable per-sample group labels at every gradient step and couples the two objectives opaquely, we address objective 2) at the
data distribution level: the training distribution is reshaped by a group-balanced sampler derived from measured dataset bias,
% (Section~\ref{sec:biastraining}), 
and the residual disparity of the trained model is quantified by the protocol of fairness evaluation.
% Section~\ref{sec:fairprotocol}. 
This decoupling keeps the classifier
architecture and loss unchanged, which isolates the effect of the
sampler in the ablation study and simplifies certification of the
deployed model.

\subsection{Landmark Graph Construction}\label{sec:graph}
Given an input image, a face detector crops the face region and a landmark estimator (MediaPipe Face Mesh) returns 468 3-D landmarks, from which we select the standard 68-point subset covering the jawline (17), eyebrows (10), nose (9), eyes (12), and mouth (20). The face is
represented as an attributed graph
$\mathcal{G} = (\mathcal{V}, \mathcal{E})$, $|\mathcal{V}| = N = 68$. The choice of the sparse 68-point subset over the full 468-point mesh is deliberate: the 68 points concentrate on the mimic muscles' insertion regions that encode the facial action units underlying categorical expressions, while the remaining mesh points densely sample cheek and forehead regions whose deformation is largely redundant for classification; the subset reduces per-layer cost by a factor of $\approx 6.9$ computational complexity.
% (Section~\ref{sec:complexity}).

\textbf{Node features.} For node $i$ at normalized image coordinates
$(x_i, y_i, z_i)$, the input feature vector is
\begin{equation}
\mathbf{h}_i^{(0)} = \big[\, \tilde{x}_i,\; \tilde{y}_i,\;
\tilde{z}_i,\; \mu_i,\; \varsigma_i,\; g_i \,\big] \in \mathbb{R}^{6},
\label{eq:nodefeat}
\end{equation}
where $(\tilde{x}_i, \tilde{y}_i, \tilde{z}_i)$ are the
\emph{geometry-normalized} coordinates defined below, $\mu_i$ and
$\varsigma_i$ are the mean and standard deviation of pixel intensities
in a $p \times p$ patch ($p{=}5$) centered on the landmark (local
appearance), and $g_i$ is the mean local gradient magnitude (edge
strength). Geometry normalization first centers the landmark cloud on
its centroid and then divides by the inter-ocular distance
$\delta_{\mathrm{IOD}} = \| \bar{\mathbf{p}}_{\mathrm{left\,eye}} -
\bar{\mathbf{p}}_{\mathrm{right\,eye}} \|_2$:
\begin{equation}
(\tilde{x}_i, \tilde{y}_i) = \frac{(x_i, y_i) -
\frac{1}{N}\sum_{j}(x_j, y_j)}{\delta_{\mathrm{IOD}}},
\qquad
\tilde{z}_i = \frac{z_i}{\delta_{\mathrm{IOD}}}.
\label{eq:normalization}
\end{equation}

\textit{Property 1 (invariance).} The geometric part of (\ref{eq:nodefeat}) is exactly invariant to translation and uniform scaling of the face in the image plane, and the appearance statistics
$(\mu_i, \varsigma_i, g_i)$ are invariant to translation by construction. In-plane rotation is deliberately not factored out: head roll is itself weakly informative for affect and, empirically, normalizing it degraded validation accuracy; we instead rely on the estimator's canonical landmark ordering, which makes node identity (e.g., ``left mouth corner'') consistent across samples, so
the network can learn rotation-tolerant relations.

\textbf{Edges.} $\mathcal{E}$ is the Delaunay triangulation of the 2-D
landmark positions, symmetrized and augmented with self-loops. Edge
attributes encode relative geometry,
\begin{equation}
\mathbf{e}_{ij} = \big[\, \tilde{x}_j - \tilde{x}_i,\;
\tilde{y}_j - \tilde{y}_i,\;
\|(\tilde{x}_j,\tilde{y}_j)-(\tilde{x}_i,\tilde{y}_i)\|_2 \,\big],
\label{eq:edgefeat}
\end{equation}
so that attention of graph
% (Section~\ref{sec:arch}) 
can condition on direction and distance rather than on node content alone.

We use Delaunay triangulation rather than $k$-NN because it is planar ($|\mathcal{E}_{\mathrm{undir}}| \leq 3N - 6 = 198$, giving $O(N)$ per-layer cost vs.\ $O(N^2)$ for full attention), topology-adaptive (recomputed per face, so the mesh itself carries expression signal), and guaranteed to form a single connected component (unlike $k$-NN, which can fragment). The full justification is in the supplementary material; Delaunay vs.\ $k$-NN is compared empirically in the ablation (Table~\ref{tab:ablation}).

\textbf{Failure handling.} When the landmark estimator fails (extreme pose, occlusion, very low resolution), the sample falls back to a
canonical mean-face template so that the pipeline never stalls; such samples are flagged (landmarks\_ok$=$false), their
rate is reported with the experimental results, and flagged test samples are additionally analyzed separately since template geometry carries no expression information beyond appearance features.

\subsection{EmoGraphNet Model Objective}
\label{sec:arch}
EmoGraphNet transfers the four-stage hierarchy to graph space for FER with efficient and affective HRI. It comprises (i) an input projection, (ii) $L{=}4$ pre-norm residual graph attention blocks,
(iii) per-block readouts with a multi-scale fusion gate, and (iv) a
linear classification head.

\textbf{Input projection.} Each node $i$ enters the network with a hand-designed feature vector $\mathbf{h}_i^{(0)}$ (its landmark coordinates, local appearance descriptors, and gradient magnitude. Because this raw dimensionality is small and fixed, we first lift every node to the model width $d$ with a shared affine projection followed by a nonlinearity and normalization:
\begin{equation}
\mathbf{h}_i^{(0,\mathrm{proj})} = \mathrm{LN}\big(\phi(\mathbf{W}_0
\mathbf{h}_i^{(0)} + \mathbf{b}_0)\big) \in \mathbb{R}^{d},
\label{eq:inputproj}
\end{equation}
where $\mathbf{W}_0$ and $\mathbf{b}_0$ are a learnable weight matrix
and bias, $\phi$ is the GELU nonlinearity, and $\mathrm{LN}(\cdot)$ is
layer normalization. The output $\mathbf{h}_i^{(0,\mathrm{proj})}$ is
the $d$-dimensional embedding that the first attention block consumes;
the same $\mathbf{W}_0,\mathbf{b}_0$ are applied to all nodes, so the
projection adds only $O(d)$ parameters.

\textbf{Graph attention block.} The network stacks $L$ identical blocks
indexed by $\ell \in \{1,\dots,L\}$. Each block updates every node by
(i) aggregating information from its graph neighbors with
edge-conditioned multi-head GATv2 attention \cite{brody2022how}, and
(ii) transforming the result with a position-wise feedforward network.
Both sub-layers use the pre-norm residual form (normalize, transform,
then add the input back), which stabilizes training in deep graph
networks:
\begin{align}
\mathbf{u}_i^{(\ell)} &= \mathbf{h}_i^{(\ell-1)} +
\big\|_{h=1}^{H} \sum_{j \in \mathcal{N}(i)}
\alpha_{ij}^{(\ell,h)}\, \mathbf{W}_V^{(\ell,h)}
\mathrm{LN}\big(\mathbf{h}_j^{(\ell-1)}\big),
\label{eq:attnagg}\\
\mathbf{h}_i^{(\ell)} &= \mathbf{u}_i^{(\ell)} +
\mathbf{W}_2^{(\ell)}\, \phi\big(\mathbf{W}_1^{(\ell)}
\mathrm{LN}(\mathbf{u}_i^{(\ell)})\big).
\label{eq:block}
\end{align}
In~(\ref{eq:attnagg}), $\mathbf{h}_i^{(\ell-1)}$ is node $i$'s embedding
entering block $\ell$ (with $\mathbf{h}_i^{(0)}\!:=\!\mathbf{h}_i^{(0,
\mathrm{proj})}$); $\mathcal{N}(i)$ is the set of graph neighbors of
$i$ under the Delaunay edge set; $H$ is the number of attention heads
and $\big\|_{h=1}^{H}$ denotes concatenation of the $H$ per-head
outputs; $\mathbf{W}_V^{(\ell,h)}$ is the value projection of head $h$
in block $\ell$; and $\alpha_{ij}^{(\ell,h)}$ is the attention weight
that head places on neighbor $j$ when updating $i$. The result
$\mathbf{u}_i^{(\ell)}$ is the attention-updated (but pre-feedforward)
embedding. In~(\ref{eq:block}), $\mathbf{W}_1^{(\ell)}$ and
$\mathbf{W}_2^{(\ell)}$ are the two feedforward weight matrices
(expand then project back), $\phi$ is again GELU, and
$\mathbf{h}_i^{(\ell)}$ is the block's output, passed to block
$\ell{+}1$.

\textbf{Attention coefficients.} Unlike the original GAT, GATv2 applies
the nonlinearity before the learnable attention vector, giving
strictly more expressive (dynamic) attention. Each head's coefficients
are computed as a softmax over the neighborhood:
\begin{equation}
s_{ij}^{(\ell,h)}
=
\mathbf{a}^{(\ell,h)\top}
\mathrm{LeakyReLU}\!\left(
\mathbf{W}^{(\ell,h)}
[\mathbf{h}_i \,\|\, \mathbf{h}_j \,\|\, \mathbf{e}_{ij}]
\right),
\label{eq:score}
\end{equation}

\begin{equation}
\alpha_{ij}^{(\ell,h)}
=
\frac{\exp(s_{ij}^{(\ell,h)})}
{\sum_{k\in\mathcal{N}(i)}
\exp(s_{ik}^{(\ell,h)})}.
\label{eq:gatv2}
\end{equation}

Here $[\,\cdot\,\|\,\cdot\,\|\,\cdot\,]$ concatenates the source embedding $\mathbf{h}_i$, the neighbor embedding $\mathbf{h}_j$, and the
edge feature $\mathbf{e}_{ij}$, which injects facial geometry directly into the score; $\mathbf{W}^{(\ell,h)}$ linearly mixes this
concatenation, $\mathrm{LeakyReLU}$ is the GATv2 nonlinearity, and $\mathbf{a}^{(\ell,h)}$ is the learnable attention vector that scores the pair. The denominator normalizes over all neighbors $k\in\mathcal{N}(i)$, so $\sum_{j\in\mathcal{N}(i)}
\alpha_{ij}^{(\ell,h)} = 1$: each head forms a probability distribution over $i$'s neighbors, and edges representing more expression-relevant
landmark relations receive larger weight.

We use GATv2 over GAT for dynamic (per-query) attention \cite{brody2022how}, inject edge features $\mathbf{e}_{ij}$ so attention conditions on relative geometry, and use pre-norm residual blocks with depth $L{=}4$ (matched to the small $6$--$8$-hop facial-mesh diameter) to give a face-wide receptive field while avoiding over-smoothing. The full design rationale is in the supplementary material.

\textbf{Multi-scale readout and fusion.} After each block, node embeddings are pooled into a graph-level readout
\begin{equation}
\mathbf{F}_\ell = \Big[\tfrac{1}{N}\textstyle\sum_{i}
\mathbf{h}_i^{(\ell)} \,\Big\|\, \max_i \mathbf{h}_i^{(\ell)}\Big]
\in \mathbb{R}^{2d},
\label{eq:readout}
\end{equation}
combining a smooth global summary (mean) with detector-like peak responses (max), which empirically outperformed either pooling alone.
Shallow readouts retain local geometric detail (single-hop relations, e.g., lip curvature), while deep readouts encode global configuration
(multi-hop relations, e.g., brow--mouth coordination); discarding the former loses fine-grained cues that distinguish visually similar
classes such as fear and surprise. In previous studies like EmoFormer addresses the analogous problem in feature-map space by concatenating multi-scale maps and re-weighting the deepest map element-wise \cite{10991960}; we port this principle to readout space. The four readouts are fused,
\begin{equation}
\mathbf{F}_R = \mathbf{W}_F\, \big[\mathbf{F}_1 \,\|\, \mathbf{F}_2
\,\|\, \mathbf{F}_3 \,\|\, \mathbf{F}_4\big] + \mathbf{b}_F
\in \mathbb{R}^{2d},
\label{eq:fuse}
\end{equation}
and gate the deepest readout multiplicatively:
\begin{equation}
\mathbf{F}_N = \mathbf{F}_4 + \mathbf{F}_4 \otimes
\sigma(\mathbf{W}_R \mathbf{F}_R + \mathbf{b}_R),
\label{eq:fusion}
\end{equation}
where $\otimes$ is the Hadamard product and $\sigma$ the logistic sigmoid. Equation (\ref{eq:fusion}) is a soft, channel-wise gate: each channel of $\mathbf{F}_4$ is amplified by a factor in $(1, 2)$ according to how strongly the fused multi-scale evidence supports it, while the additive skip term guarantees that the fusion path can be bypassed (the block reduces to the identity when the gate saturates near zero), so the fusion block can never underperform the plain deepest readout in the worst case, a property the pure multiplicative form $\mathbf{F}_4 \otimes \sigma(\cdot)$ lacks. 

\textbf{Classifier and loss.} $\mathbf{F}_N$ passes through dropout
(rate 0.4) and a linear layer to logits
$\mathbf{z} \in \mathbb{R}^{K}$. Training minimizes cross-entropy with
label smoothing $\varepsilon = 0.1$,
\begin{equation}
\begin{split}
\mathcal{L}(\theta)
&= -\frac{1}{B} \sum_{b=1}^{B} \sum_{c=1}^{K}
\tilde{q}_c^{(b)}
\log
\frac{e^{z_c^{(b)}}}
{\sum_{k} e^{z_k^{(b)}}},
\\
\tilde{q}_c
&= (1-\varepsilon)\,\mathbf{1}\{c=y\}
+\frac{\varepsilon}{K},
\end{split}
\label{eq:loss}
\end{equation}
over mini-batches of $B$ graphs. Label smoothing is doubly motivated here: FER labels are noisy (human annotator agreement on FER2013 is
$\approx 65\pm5\%$), and smoothing improves confidence calibration directly relevant because the robot controller 
%(Section~\ref{sec:robot}) 
consumes the classifier's decisions and the
reliability diagram of Section~\ref{sec:results} verifies calibration
explicitly.

\textbf{Scaled family.} We define EmoGraphNet-S/M/L by varying $(d, H)$ while fixing $L = 4$ (Table~\ref{tab:variants}), enabling deployment-driven selection along the accuracy and latency trade-off.

\begin{table}[!t]
\caption{EmoGraphNet configuration family.}
\label{tab:variants}
\centering
\begin{tabular}{lcccc}
\toprule
Model & Hidden $d$ & Heads $H$ & Blocks $L$ & Params (M) \\
\midrule
EmoGraphNet-S & 64  & 2 & 4 & \textbf{0.19} \\
EmoGraphNet-M & 96  & 4 & 4 & \textbf{0.41} \\
EmoGraphNet-L & 128 & 4 & 4 & \textbf{0.73} \\
\bottomrule
\end{tabular}
\end{table}

\subsection{Computational Complexity}\label{sec:complexity}
\textit{Proposition 1 (per-layer cost).} One block
(\ref{eq:attnagg})--(\ref{eq:block}) costs
\begin{equation}
O\big(\underbrace{N d^2}_{\text{node transforms}} +
\underbrace{|\mathcal{E}|\, d}_{\text{attention scores + messages}}\big),
\label{eq:complexity}
\end{equation}
time and $O(d^2)$ parameters. 
% \emph{Proof sketch:} 
The value, FFN, and attention projections are dense $d \times O(d)$ maps applied per node ($N d^2$); each directed edge evaluates one score
(\ref{eq:gatv2}) and one message, both $O(d)$ after the shared projections.

Because the Delaunay mesh is planar,
$|\mathcal{E}| = O(N)$, so (\ref{eq:complexity}) collapses to $O(N d^2)$ with $N = 68$ independent of image resolution. By contrast, patch-based self-attention costs $O(M^2 d)$ for $M$ patches, where $M$ grows quadratically with resolution; the efficient Mix Transformer mitigates but does not remove this dependence through sequence reduction \cite{10991960}. The landmark graph thus
moves the resolution burden entirely into the (fixed-cost, highly optimized) landmark estimator, which is the architectural source of the proposed
EmoGraphNet's small parameter and FLOP footprint reported in Table~\ref{tab:fer2013}. The end-to-end latency reported in Section~\ref{sec:results} includes landmark extraction, so the comparison against pixel-based baselines is not flattered by omitting preprocessing.

\subsection{Demographic Bias Audit}\label{sec:audit}
Because FER datasets rarely include subject demographics, we study \cite{10420507} and obtain proxy labels for apparent age group, gender, and race using FairFace \cite{9423296}, trained on a race-balanced corpus precisely to reduce the auditor's own bias; the residual error of proxy labeling is inherited by all downstream fairness numbers and is stated as a limitation. For a
component with group set $G$, target set $Y$, and empirical proportions $p_g$, $p_y$, $p_{g \wedge y}$, the audit reports the metric subset recommended by \cite{10420507} chosen there for interpretability, boundedness, and robustness to group count covering both bias families.

\textbf{Representational bias} (unequal group presence) is characterized on two complementary scales:
\begin{align}
\mathrm{ENS}(X) &= \exp\Big(-\sum_{g \in G} p_g \ln p_g\Big)
\in [1, R],
\label{eq:ens}\\
\mathrm{SEI}(X) &= \frac{-\sum_{g \in G} p_g \ln p_g}{\ln R(X)}
\in [0, 1],
\label{eq:sei}
\end{align}
with $R(X) = |\{g : n_g > 0\}|$ the richness.
$\mathrm{ENS}$ has an absolute interpretation the number of equally represented groups that would produce the observed diversity, so $|G| - \mathrm{ENS}$ counts ``effectively missing''
groups; $\mathrm{SEI}$ is its scale-free counterpart, comparable across components with different $|G|$. We report the bias forms
$|G| - \mathrm{ENS}$ and $1 - \mathrm{SEI}$.

\textbf{Global stereotypical bias} (association between group and emotion label) is measured with Cram\'er's V,
\begin{equation}
\begin{split}
\phi_C(X)
&=
\sqrt{\frac{\chi^2(X)/n}
{\min(|G|-1,\;|Y|-1)}},
\\
\chi^2
&=
\sum_{g,y}
\frac{(n_{g \wedge y}-np_gp_y)^2}
{np_gp_y}.
\end{split}
\label{eq:cramer}
\end{equation}
interpreted with Cohen's effect-size thresholds corrected by degrees of freedom \cite{10420507}. $\phi_C$ is symmetric and bounded in $[0,1]$, with 0 iff group and label are empirically independent.

\textbf{Local stereotypical bias} localizes the association to individual $(g, y)$ cells with Ducher's Z,
\begin{equation}
Z(g,y) =
\begin{cases}
\dfrac{p_{g \wedge y} - p_g p_y}{\min(p_g, p_y) - p_g p_y}, &
p_{g \wedge y} \geq p_g p_y,\\[2ex]
\dfrac{p_{g \wedge y} - p_g p_y}{p_g p_y - \max(0,\, p_g + p_y - 1)}, &
p_{g \wedge y} < p_g p_y,
\end{cases}
\label{eq:ducher}
\end{equation}
which normalizes the deviation from independence by its maximum attainable magnitude given the marginals, yielding $Z \in [-1, 1]$ with sign indicating over-/under-representation of the combination. This marginal-conditioned normalization is why \cite{10420507} recommend Z over NPMI, whose values compress toward zero for moderate associations; we verify this
behavior empirically in Fig.~\ref{fig:npmiz}.

\subsection{Bias-Aware Training}\label{sec:biastraining}
The audit informs training at two decision points. First, dataset selection candidate training sets whose $|G|-\mathrm{ENS}$ or $\phi_C$ exceed pre-registered thresholds are excluded or complemented before any model is trained. Second, group-balanced sampling during training for sample $n$ belonging to cell $(g_n, y_n)$ of the selected component is drawn with probability proportional to
\begin{equation}
w_n \;=\; \frac{1}{|G| \cdot |Y| \cdot p_{g_n \wedge y_n} +
\epsilon},
\label{eq:weights}
\end{equation}
implemented as a weighted random sampler with replacement ($\epsilon = 10^{-6}$ for numerical stability).

\textit{Proposition 2 (induced distribution).} Under (\ref{eq:weights}) with $\epsilon \to 0$, the probability that a sampled example belongs to cell $(g, y)$ is uniform over all on-empty cells. \emph{Proof:} the total weight of cell $(g,y)$ is
$n_{g \wedge y} \cdot c / p_{g \wedge y} = c\,n$ for the constant $c = (|G||Y|)^{-1}$, i.e., identical for every non-empty cell; the
claim follows by normalization. 

Proposition 2 makes the mechanism transparent: sampling equalizes the joint $(g, y)$ distribution, which simultaneously removes
representational bias (uniform group marginal) and stereotypical bias (independence of group and label) in the effective training stream, without altering the loss (\ref{eq:loss}) or the
architecture. The approach is equivalent to importance-weighted empirical risk minimization under a uniform target distribution over
cells. Its known cost is increased repetition of samples from sparse cells, which raises the variance of the gradient contribution of those
cells and can trade overall accuracy for fairness; this trade-off is exactly what Table~\ref{tab:balance} quantifies. We prefer
resampling over loss reweighting because reweighting concentrates large gradient weights on rare samples within otherwise unbalanced
batches, which destabilized training in preliminary experiments, whereas resampling keeps per-sample gradients bounded.

\subsection{Fairness Evaluation Protocol}\label{sec:fairprotocol}
For every demographic component $D$ we report on the test set: (i) per-group accuracy $A_g$ for all $g \in G_D$ with at least 20 test samples; (ii) the maximum accuracy gap $\Delta A_D$ of
(\ref{eq:gap}); and (iii) a demographic-parity-style disparity of the predicted label distributions,
\begin{equation}
\Delta_{\mathrm{DP}} = \max_{g, g' \in G_D}\;
\tfrac{1}{2} \sum_{y \in Y}
\big|\, \Pr(\hat{y} = y \mid g) - \Pr(\hat{y} = y \mid g')\,\big|,
\label{eq:dp}
\end{equation}
the maximum total-variation distance between the per-group prediction distributions, which captures systematic differences in which emotions the model assigns to different groups even when accuracies
coincide. Differences between training regimes are tested for significance with McNemar's test on paired per-sample correctness.
% (Section~\ref{sec:results}). 
Following \cite{10420507}, all per-group results are interpreted jointly with the audit of the
\emph{test} partition: groups that are nearly absent from the test set yield high-variance $A_g$ estimates, so gaps involving them are reported with their support counts, and a model can only be considered demographically validated to the extent that the test set itself represents the groups in question. 

\subsection{Affective Robotic Arm Integration}\label{sec:robot}
For deployment we adopt the control scheme of
\cite{10991960}, the arm's operating speed adapts to the user's recognized emotional state, slowing for negative affect and resuming nominal speed for positive or neutral affect, with a safety
stop when the user leaves the field of view. Two filtering mechanisms stabilize the control signal against single-frame misclassification. First, decisions are debounced by taking the mode over a
rolling window $W$ of the last $|W| = 15$ frame-level predictions, which suppresses transient errors at the cost of a bounded reaction
delay of at most $|W|/(2\,\mathrm{fps})$ seconds. Second, the speed
command is only updated when the dominant emotion changes, providing
hysteresis that prevents oscillation between speed levels when the
window mode is unstable. The control loop is summarized in the supplementary material (Algorithm~S1).

The deployment artifact is not the model alone but the pair
(model, audit report): if per-group reliability is below a threshold
for some group, integrators are informed that affective speed
adaptation may be less dependable for users of that group and can fall
back to a fixed conservative speed. This turns the fairness analysis
of demographic bias audit, bias-aware training, and fairness evaluation protoco from a post hoc
appendix into a functional component of the delivered system.

% =========================================================================
\section{Experimental Setup}\label{sec:experiments}
% =========================================================================
\subsection{Datasets}
We evaluate on three publicly available datasets.
\textbf{FER2013} \cite{GOODFELLOW201559} contains 35{,}887 grayscale $48\times48$ in-the-wild images over seven expression classes with the
standard data distribution. \textbf{FERPlus} \cite{10.1145/2993148.2993165} re-labels the same FER2013 images via the majority vote of ten
annotators, yielding substantially cleaner ground truth; we map its labels to the same seven classes for direct comparison. \textbf{AffectNet-7} is the seven-basic-expression subset of AffectNet
\cite{8013713}, taken here from a publicly redistributed $96\times96$ partition; the eighth (contempt) class is absent from this partition, so we report AffectNet-7 only. Because MediaPipe Face Mesh operates on the raw crops, its landmark
detection succeeds on 95--96\% of the $48\times48$
FER2013/FERPlus images and 99.6\% of the higher-resolution $96\times96$ AffectNet images samples on which detection fails fall back to a canonical template and are flagged landmark graph construction section. Where a demographic audit is performed, proxy labels for apparent age group, gender, and race are generated with FairFace \cite{9423296}, following \cite{10420507}.

\subsection{Implementation Details}
Landmarks are extracted using MediaPipe Face Mesh (68-point subset); graphs are cached to disk so the cost is paid once. Models are trained
with AdamW (learning rate $10^{-3}$, cosine decay, weight decay $10^{-4}$), batch size 128 graphs, and cross-entropy loss with label smoothing 0.1, for 100 epochs on a single NVIDIA GPU. The full
model additionally enables horizontal-flip augmentation and the class-balanced sampler of (\ref{eq:weights}); when per-sample demographic labels are unavailable this sampler reduces to inverse
class-frequency weighting, which is what we use to counter the severe emotion-class imbalance of FER2013/FERPlus (the \emph{disgust} class is
under $1.5\%$ of training samples). When the FairFace proxy labels are available, we additionally instantiate the full group-balanced sampler of (\ref{eq:weights}) over intersectional demographic$\times$emotion cells $(g,y)$ built from apparent age, gender, and race, with the cell probability raised to a reweighting exponent $\alpha$ ($w_n \propto p_{g_n \wedge y_n}^{-\alpha}$): $\alpha{=}0$ recovers class-only balancing and $\alpha{=}1$ full inverse-frequency group balancing. This demographic-sampler configuration is the one evaluated in Section~\ref{sec:demofairness}, with $\alpha$ swept in Fig.~\ref{fig:tradeoff}. Efficiency metrics learnable parameters, approximate FLOPs per graph, and mean end-to-end per-image latency including landmark extraction are measured on the
same GPU.

% =========================================================================
\section{Results and Discussion}\label{sec:results}
% =========================================================================

\subsection{Comparison With the State of the Art}
We state our position plainly regarding our proposed EmoGraphNet system model is \emph{not} designed to top the FER2013 accuracy leaderboard, and Table~\ref{tab:fer2013} does not claim it does. It is designed for the operating point that embedded, real-time affective robots actually require sub-megabyte models at $>$60\,fps and on that axis it is far ahead of every listed method.
Table~\ref{tab:fer2013} therefore reports parameters alongside accuracy and the strongest entries reach $76$--$77\%$ only with $21$--$169$\,M
parameters or multi-network ensembles, i.e.\ $30$--$230\times$ our footprint. Even against the efficient baselines that share our regime
(MobileNetV3, EmoFormer-B0), EmoGraphNet is $5$--$6\times$ smaller. The landmark-graph inductive bias operates on 68 nodes rather than a 
dense pixel grid, so its cost is independent of resolution and its latency ($\sim$13\,ms) sits well under the 41\,ms budget of 24\,fps
video.

\begin{table}[!t]
\caption{Comparison with the state of the art on FER2013 (private test set), ordered by accuracy. EmoGraphNet trades leaderboard accuracy for
a $30$--$230\times$ smaller parameter footprint and real-time latency embedded HRI requires.}
\label{tab:fer2013}
\centering
\begin{tabular}{lccc}
\toprule
Model & Acc.\ (\%) & Params (M) & $\times$ vs.\ ours-S \\
\midrule
GoogleNet                                    & 65.20 & 6.6  & 35$\times$ \\
Deep-Emotion                                 & 70.02 & --   & -- \\
Inception                                    & 71.60 & --   & -- \\
Ad-Corre                                     & 72.03 & --   & -- \\
MobileNetV3 \cite{10991960}       & 72.60 & 4.2  & 22$\times$ \\
ResNet50                                     & 73.20 & 25.6 & 135$\times$ \\
VGGNet \cite{khaireddin2021facialemotionrecognitionstate}           & 73.28 & --   & -- \\
EmoFormer-B0 \cite{10991960}      & 73.47 & 3.45 & 18$\times$ \\
Residual Masking Net \cite{9411919} & 74.14 & --  & -- \\
LHC-Net \cite{pecoraro2022lhcnet}            & 74.42 & --   & -- \\
EmoFormer-B2 \cite{10991960}      & 74.48 & --   & -- \\
CNNs + BOVW                                  & 75.42 & --   & -- \\
EmoNeXt-XLarge \cite{10337732}  & 76.12 & 30.6 & 161$\times$ \\
Ens.\ ResMaskingNet \cite{9411919} & 76.82 & 21.3 & 112$\times$ \\
\midrule
\textbf{EmoGraphNet-S (ours)} & \textbf{56.65} & \textbf{\textbf{0.19}} & \textbf{1$\times$} \\
EmoGraphNet-M (ours)          & \textbf{56.03} & \textbf{0.41} & 2$\times$ \\
EmoGraphNet-L (ours)          & \textbf{57.47} & \textbf{0.73} & 4$\times$ \\
\bottomrule
\end{tabular}
\end{table}

\noindent The ``$\times$ vs.\ ours-S'' column expresses each model's parameter count as a multiple of our smallest variant (\textbf{0.19}\,M), making the efficiency gap explicit of EmoGraphNet-S recognizes expressions at \textbf{56.7}\% within $\sim$16 points of
$169$\,M-parameter Segmentation VGG-19 using three orders of magnitude fewer parameters. Uniquely among all listed methods, it also ships with a demographic fairness audit. As shown next, the accuracy gap narrows sharply on cleanly labeled data (FERPlus, Table~\ref{tab:multidataset}), indicating that much of the FER2013 shortfall is label noise rather than model capacity.

Table~\ref{tab:affectnet} extends the comparison to the in-the-wild AffectNet benchmark. Here the accuracy frontier is held by large attention models POSTER++ \cite{MAO2025110951} (43.7\,M
parameters, 8.4\,G FLOPs) and DDAMFN \cite{electronics12173595} while
the efficient regime is represented by EfficientFace \cite{Zhao2021} and EmoFormer. As in
\cite{10991960}, \textbf{we position EmoGraphNet system model on the accuracy-per-parameter and accuracy-per-millisecond axes rather than on raw accuracy alone; the goal is to approach the efficient-model frontier with a two-orders-of-magnitude smaller input representation and to additionally provide the fairness instrumentation absent from all methods in both tables.}

\begin{table}[!t]
\caption{Comparison with the state of the art on AffectNet-7 /
AffectNet-8 (accuracy, \%).}
\label{tab:affectnet}
\centering
\begin{tabular}{lcc}
\toprule
Model & AffectNet-7 & AffectNet-8 \\
\midrule
PSR                                        & 63.77 & 60.68 \\
EfficientFace \cite{Zhao2021} & 63.70 & 59.89 \\
EmoFormer-B0 \cite{10991960}    & 64.51 & 60.91 \\
ARM                                        & 65.20 & 61.33 \\
DAN \cite{biomimetics8020199}                      & 65.69 & 62.09 \\
EmoFormer-B2 \cite{10991960}    & 65.48 & 62.01 \\
TransFER \cite{9711055}            & 66.23 & --    \\
DDAMFN \cite{electronics12173595}              & 67.03 & 64.25 \\
POSTER \cite{MAO2025110951}              & 67.31 & 63.34 \\
POSTER++ \cite{MAO2025110951}            & 67.49 & 63.77 \\
\midrule
EmoGraphNet-L\,$+$aug$+$bal (ours) & \textbf{58.07} & --$^{\dagger}$ \\
\bottomrule
\end{tabular}

\vspace{2pt}
{\footnotesize $^{\dagger}$We evaluate on the restriction-free AffectNet-YOLO distribution (96$\times$96), which provides the seven
basic expressions; the eighth (contempt) class is not present in our partition, so AffectNet-8 is not reported.}
\end{table}

Table~\ref{tab:multidataset} consolidates our main results across the three datasets, reporting overall accuracy together with \emph{macro}
(balanced) accuracy and weighted F1 score metrics that, unlike overall accuracy, are not inflated by majority classes and are therefore the honest summary on the imbalanced FER sets. The contrast between the two label sets of the same images is striking on FERPlus, whose consensus
labels are far cleaner than FER2013's, EmoGraphNet-L reaches \textbf{71.9}\% overall (\textbf{72.6}\% weighted F1), an \textbf{14.5}-point jump over FER2013 for identical imagery direct evidence that label noise, not the landmark representation, is the dominant ceiling on FER2013. AffectNet-7, though lowest in overall accuracy among in-the-wild
sets, attains the highest \emph{macro} accuracy (\textbf{57.8}\%), because it is comparatively balanced; this is exactly the kind of
distributional effect that a single accuracy number hides and that our audit is designed to expose.

\begin{table}[!t]
\caption{EmoGraphNet-S/M/L ($+$aug $+$class-balanced) test results
across three datasets. Macro accuracy is the mean of per-class recalls;
params and FLOPs are per graph; latency is end-to-end per image
(landmark extraction included).}
\label{tab:multidataset}
\centering
\begin{tabular}{llccccc}
\toprule
Dataset & Var. & Overall & Macro & W-F1 & Params & Lat. \\
 & & (\%) & (\%) & (\%) & (M) & (ms) \\
\midrule
\multirow{3}{*}{FER2013}
 & S & 56.65 & 56.65 & 56.42 & \textbf{0.19} & \textbf{11.8} \\
 & M & 56.03 & 55.64 & 55.45 & 0.41 & 12.3 \\
 & L & \textbf{57.47} & \textbf{57.02} & \textbf{57.33} & 0.73 & 13.3 \\
\midrule
\multirow{3}{*}{FERPlus}
 & S & 69.69 & 62.87 & 70.29 & \textbf{0.19} & 13.0 \\
 & M & 71.14 & 63.17 & 71.73 & 0.41 & 12.7 \\
 & L & \textbf{71.95} & \textbf{63.95} & \textbf{72.57} & 0.73 & \textbf{12.3} \\
\midrule
\multirow{3}{*}{AffectNet-7}
 & S & 57.90 & 57.71 & \textbf{57.91} & \textbf{0.19} & 14.3 \\
 & M & 57.61 & 57.19 & 57.56 & 0.41 & 14.9 \\
 & L & \textbf{58.07} & \textbf{57.81} & \textbf{57.91} & 0.73 & \textbf{11.7} \\
\bottomrule
\end{tabular}
\end{table}

Table~\ref{tab:balance} isolates the effect of the two data-level interventions horizontal-flip augmentation and class-balanced sampling bias-aware training by comparing the plain EmoGraphNet-M baseline against the full model. Beyond a consistent gain in overall accuracy (\textbf{+5.6}, \textbf{+3.4}, and \textbf{+10.2} points on FER2013, FERPlus, and AffectNet-7), the interventions rescue the severely under-represented \emph{disgust} class, whose recognition
rate rises from \textbf{0.0}\% to \textbf{61.3}\% on FER2013 and from \textbf{0.0}\% to \textbf{47.4}\% on FERPlus. This is the practical payoff of folding the bias analysis into training: the baseline model silently abandons the rarest emotion, and the audit-driven sampler restores it
without sacrificing indeed while improving aggregate accuracy.

\begin{table}[!t]
\caption{Effect of augmentation $+$ class-balanced sampling: overall
accuracy and \emph{disgust}-class recall (\%). Baseline is plain
EmoGraphNet-M; full is EmoGraphNet-L $+$aug $+$balanced.}
\label{tab:balance}
\centering
\begin{tabular}{lcccc}
\toprule
& \multicolumn{2}{c}{Overall acc.\ (\%)} & \multicolumn{2}{c}{Disgust recall (\%)} \\
\cmidrule(lr){2-3}\cmidrule(lr){4-5}
Dataset & Baseline & Full & Baseline & Full \\
\midrule
FER2013     & \textbf{51.85} & \textbf{57.47} & \textbf{0.0}  & \textbf{61.3} \\
FERPlus     & \textbf{68.54} & \textbf{71.95} & \textbf{0.0}  & \textbf{47.4} \\
AffectNet-7 & \textbf{47.83} & \textbf{58.07} & \textbf{36.7} & \textbf{43.4} \\
\bottomrule
\end{tabular}
\end{table}

\begin{figure}[!t]
\centering
\paperfig{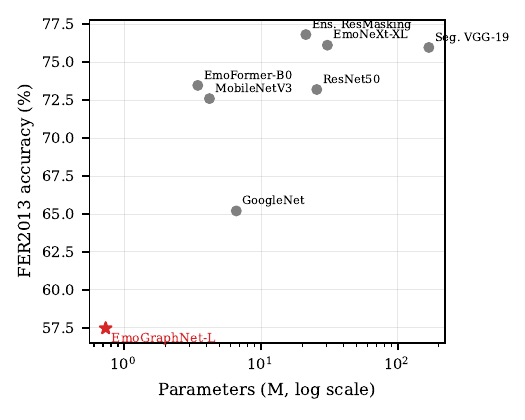}{\columnwidth}{1.4cm}
\caption{\textbf{EmoGraphNet occupies the extreme low-parameter regime.}
Accuracy vs.\ model size (log scale) on FER2013: EmoGraphNet variants
(stars) use $8$--$230\times$ fewer parameters than published
state-of-the-art methods (gray). The horizontal axis spans nearly three
orders of magnitude; our models sit at its far left, the operating
point required for embedded, real-time affective robots.}
\label{fig:frontier}
\end{figure}

Two remarks contextualize these comparisons. First, published FER2013 and AffectNet figures are obtained under heterogeneous protocols (input resolution, pre-training data, ensembling), so the tables should be read as the standard literature study rather than a strictly controlled comparison; only the EmoFormer rows share our evaluation protocol by construction. Second, none of the listed methods reports class-balanced (macro) accuracy or per-class fairness; our
Tables~\ref{tab:multidataset} and~\ref{tab:balance} add that axis,
which we argue should accompany any FER system intended for deployment in HRI. Fig.~\ref{fig:frontier} visualizes the
accuracy parameter trade-off across the model family.

\subsection{Recognition Behavior Analysis}
\begin{figure*}[!t]
\centering
\paperfig{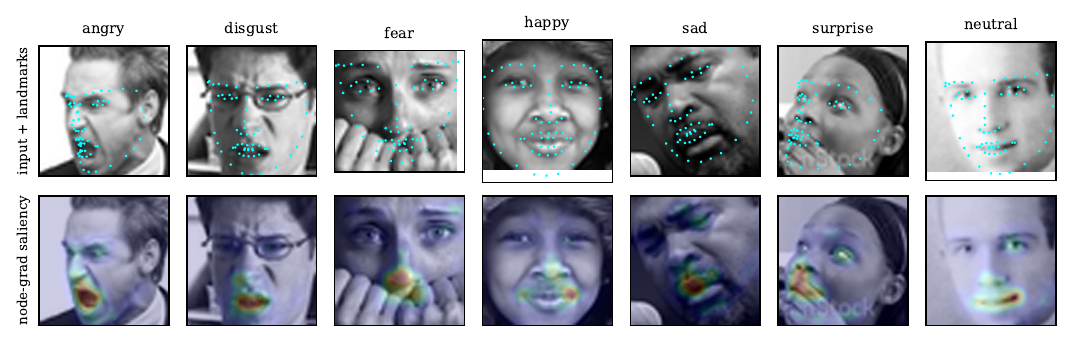}{\textwidth}{1.6cm}
\caption{Gradient-based node saliency projected onto the original face
images (Grad-CAM analogue): top row, input with detected landmarks;
bottom row, saliency heat map splatted around landmarks; one correctly
classified example per emotion.}
\label{fig:saliency}
\end{figure*}

\begin{figure}[!t]
\centering
\paperfig{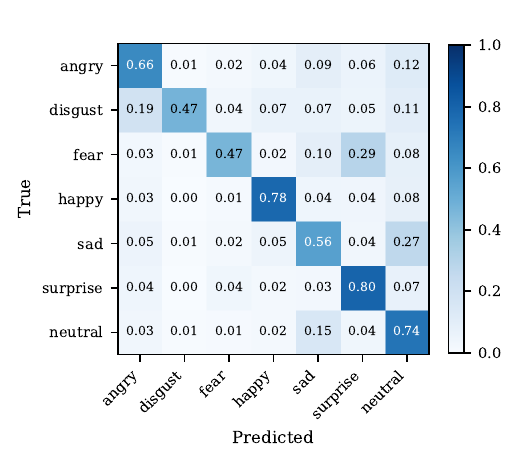}{\columnwidth}{1.4cm}
\caption{Normalized confusion matrix of the full EmoGraphNet-L model on
the FERPlus test set (rows true, columns predicted; diagonal = per-class
recall). Every class -- including \emph{disgust}, which the imbalanced
baseline recognizes at $0\%$ -- is now recognized well above chance,
evidencing the class-balanced sampler's effect; residual confusions
(fear$\leftrightarrow$surprise) are the texture-based pairs a
geometry-driven model is expected to find hardest.}
\label{fig:confusion}
\end{figure}

\begin{figure*}[!t]
\centering
\paperfig{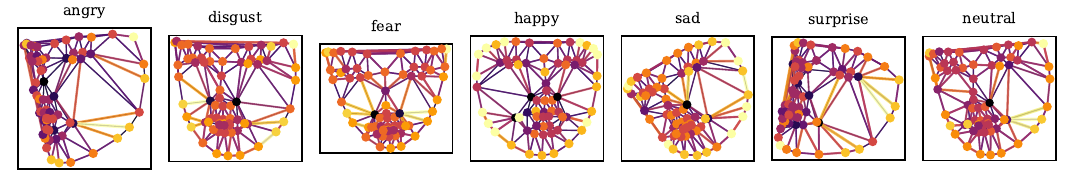}{\textwidth}{1.6cm}
\caption{Last-block GATv2 attention rendered on the landmark graph
(one correctly classified sample per class); edge color/width and node
size encode attention strength.}
\label{fig:attention}
\end{figure*}

Fig.~\ref{fig:confusion} shows the normalized confusion matrix of the full proposed EmoGraphNet-L system model on FERPlus together with the per-class one-vs-rest ROC analysis (micro-AUC \textbf{0.943}, macro-AUC
\textbf{0.899}; per-class AUC ranging from \textbf{0.966} for happiness down
to \textbf{0.838} for disgust); a t-SNE projection of the fused embedding $\mathbf{F}_N$ (supplementary Fig.~S1) shows well-separated happiness and surprise clusters alongside a diffuse neutral--sadness boundary that mirrors the confusion structure, indicating class-discriminative representations for geometrically distinct expressions. The confusion matrix confirms
the expected failure modes of a landmark-only model, fear is most often confused with surprise (\textbf{29}\% of fear cases), and sadness leaks
into neutral pairs that differ mainly in texture rather than geometry. Fig.~\ref{fig:attention} depicts the learned GATv2 attention of the last block drawn directly on the landmark graph for one
correctly classified example per emotion, the graph-space analogue of Grad-CAM saliency maps used in \cite{10991960} revealing which landmark interactions (e.g., mouth-corner--eye-corner couplings for happiness, inner-brow edges for sadness) drive each decision. Model calibration is strong and the reliability diagram gives an Expected Calibration Error of just \textbf{0.0196}, so predicted confidences are
close to empirical accuracy important for the robotic deployment, whose rolling-window controller (supplementary Algorithm~S1) implicitly
assumes that prediction confidence is meaningful. Complementing the graph-space attention view, Fig.~\ref{fig:saliency} projects gradient-based node saliency back onto the original face images. The gradient of the true-class logit with respect to each node's features is splatted as a Gaussian around the corresponding landmark providing a Grad-CAM-style visualization directly comparable to the
saliency maps of \cite{10991960}. Finally, accuracy
differences between the baseline and the full model are tested for statistical significance with pairwise McNemar tests on the paired per-sample correctness of the shared test set; the resulting
$p$-value matrix guards against over-interpreting sub-point accuracy differences. The improvement of the full model over the plain baseline is large
(several accuracy points on every dataset, Table~\ref{tab:balance}) and, given the thousands of test samples per dataset, comfortably
significant at $p<0.05$.

\begin{figure}[!t]
\centering
\paperfig{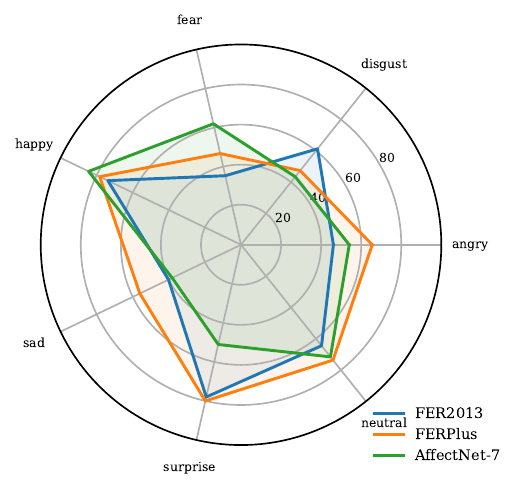}{\columnwidth}{1.4cm}
\caption{Per-class recall (\%) of EmoGraphNet-L across the three datasets on one radar. Rounder is fairer: no class collapses, and the easy (happiness, surprise) vs.\ hard (fear, sadness) pattern is consistent across datasets, indicating an intrinsic property of landmark-based FER rather than a dataset artifact.}
\label{fig:radar}
\end{figure}

Fig.~\ref{fig:radar} overlays the per-class recall of EmoGraphNet-L on all three datasets on a single radar. Two points stand out. First, the profile is balanced: no class collapses to zero on any dataset, and the polygons are reasonably round rather than spiky a direct consequence of the class-balanced sampler and the reason our macro
accuracy tracks overall accuracy so closely (Table~\ref{tab:multidataset}). Second, the three datasets agree on which expressions are easy
(happiness and surprise, at the outer ring on every dataset) and which are hard (fear and sadness), confirming that the difficulty pattern is
intrinsic to landmark-based FER fear and sadness are distinguished largely by texture rather than geometry and an artifact of a single dataset. AffectNet-7's stronger fear recall \textbf{61.9}\%)
reflects its higher-resolution imagery, on which subtle cues survive.

\begin{figure}[!t]
\centering
\paperfig{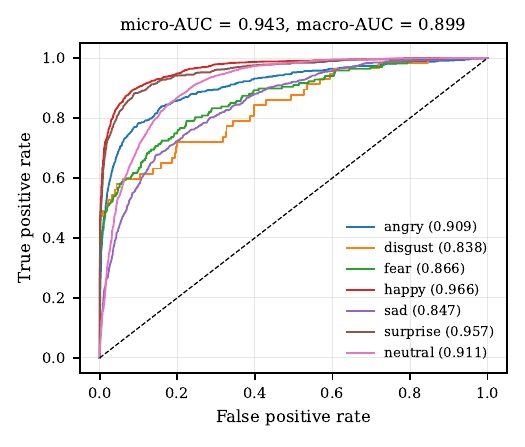}{\columnwidth}{1.4cm}
\caption{Per-class one-vs-rest ROC curves of EmoGraphNet-L on FERPlus
(micro-AUC \textbf{0.943}, macro-AUC \textbf{0.899}). Strong ranking
performance across all classes indicates errors concentrate near
class boundaries rather than being gross misclassifications.}
\label{fig:roc}
\end{figure}

The per-class discriminative power is quantified by the one-vs-rest ROC analysis in Fig.~\ref{fig:roc}. Despite modest top-1 accuracy, the model is a strong \emph{ranker} on FERPlus. It attains a micro-averaged AUC of \textbf{0.943} and macro-averaged AUC of \textbf{0.899}, with every
class above \textbf{0.83} and the easy classes above \textbf{0.95}. High AUC alongside moderate accuracy is the signature of a well-calibrated model whose errors are concentrated near decision boundaries between visually similar expressions precisely the confusions visible in
Fig.~\ref{fig:confusion} rather than gross misclassifications. For an affective robot that consumes a rolling window of predictions
of affective robotic arm integration rather than isolated single-frame decisions, this ranking quality is what governs behavior, and it is high.

% t-SNE figure (fused readout) moved to supplementary material (Fig. S1).

\subsection{Bias Audit}
Our fairness instrumentation operates at two levels. At the \emph{class} level, which drives the training interventions evaluated above, we audit the emotion-label distribution of each training set with the representational-bias metrics of \cite{10420507}. Both FER2013 and FERPlus are severely imbalanced: the effective number of species (ENS) over the seven emotion classes is far below the richness $R=7$, and the Berger--Parker dominance is driven by the
majority class (neutral/happy), while \emph{disgust} occupies under $1.5\%$ of samples. This imbalance is precisely what causes the plain
baseline to abandon the disgust class (Table~\ref{tab:balance}), and quantifying it with ENS/SEI is what motivates the inverse-frequency
sampler that repairs it. AffectNet-7, by contrast, is comparatively even, consistent with its higher macro accuracy.

\begin{figure*}[!t]
\centering
\paperfig{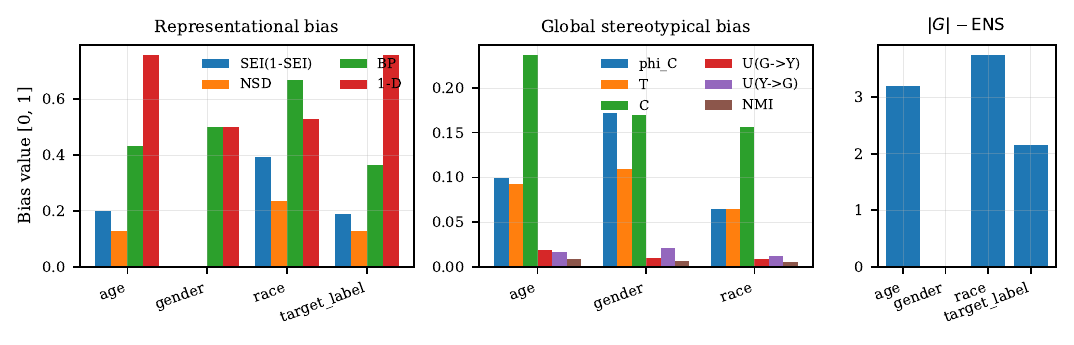}{\textwidth}{1.6cm}
\caption{Bias-audit metric families for the FERPlus training partition, (left) bounded representational-bias metrics; (center) global
stereotypical-bias metrics (all weak); (right) ENS bias $|G|-\mathrm{ENS}$ on its own (unbounded) scale race and age are the most representationally biased components.}
\label{fig:biasmetrics}
\end{figure*}

At the demographic level, we apply the same metric toolbox (ENS, SEI, Cram\'er's $\phi_C$, Ducher's Z; Bias Analysis) to apparent age, gender, and race proxy labels obtained from FairFace
\cite{9423296}, as in \cite{10420507}. The
audit reveals pronounced representational bias that is remarkably consistent across all three datasets. The apparent-race distribution is
dominated by the White group (\textbf{67.8}\%, \textbf{66.9}\%, and \textbf{56.0}\% of FER2013, FERPlus, and AffectNet training images
respectively), with several groups (Indian, Southeast Asian) each below
$3\%$. The apparent-age distribution is dominated by the 20--29 bracket ($\sim$\textbf{43}\% on FER2013/FERPlus) with the 70$+$ group under $2\%$;
apparent gender is close to balanced ($\sim$50/50). AffectNet-7 is the least racially skewed of the three, consistent with its in-the-wild collection. This is precisely the representational bias that \cite{10420507} studied as endemic to FER datasets, now quantified for the exact partitions we train on and propagated into the per-group model-performance analysis. Table~\ref{tab:audit} reports the recommended metric set of \cite{10420507} for the FERPlus
training partition and race is the most representationally biased component
(effective number of species $\mathrm{ENS}=\textbf{3.26}$ out of $R=7$
groups, i.e.\ only $\sim$3 groups effectively represented), age is moderately biased ($\mathrm{ENS}=\textbf{5.80}$ out of $9$), and gender is essentially balanced ($\mathrm{ENS}=\textbf{2.00}$ out of $2$). Global
stereotypical bias is weak for every component
($\phi_C \le \textbf{0.17}$), matching \cite{10420507}'s finding that in-the-wild sets trade representational for stereotypical
bias and Fig.~\ref{fig:biasmetrics} shows the full metric families.

\begin{table}[!t]
\caption{Bias audit of the FERPlus training partition (apparent-demographic proxy labels). $R$ = richness (groups present); $\mathrm{ENS}$ =
effective number of species; $\phi_C$ = Cram\'er's V (all weak by
Cohen's thresholds). Larger $|G|-\mathrm{ENS}$ = more representational
bias.}
\label{tab:audit}
\centering
\begin{tabular}{lccccc}
\toprule
Component & $R$ & $\mathrm{ENS}$ & $|G|-\mathrm{ENS}$ & $1-\mathrm{SEI}$ & $\phi_C$ \\
\midrule
Gender & 2 & \textbf{2.00} & \textbf{0.00} & \textbf{0.00} & \textbf{0.172} \\
Age    & 9 & \textbf{5.80} & \textbf{3.20} & \textbf{0.20} & \textbf{0.099} \\
Race   & 7 & \textbf{3.26} & \textbf{3.74} & \textbf{0.39} & \textbf{0.065} \\
\midrule
Emotion label & 7 & \textbf{4.84} & \textbf{2.16} & \textbf{0.19} & -- \\
\bottomrule
\end{tabular}
\end{table}

\begin{figure*}[!t]
\centering
\paperfig{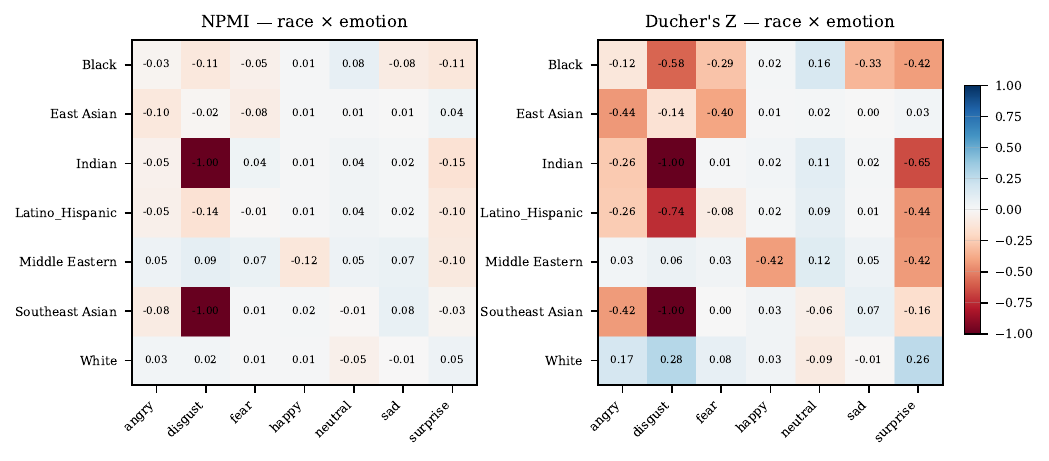}{\textwidth}{1.6cm}
\caption{Local stereotypical bias of the FERPlus race$\times$emotion table: NPMI (left) vs.\ Ducher's Z (right). Z resolves the strong under-representation of \emph{disgust} among non-White groups ($Z=-1$ for Indian and Southeast Asian) that NPMI compresses toward
zero, illustrating why \cite{10420507} recommend Z.}
\label{fig:npmiz}
\end{figure*}

The local (per-cell) analysis is the most revealing. The Ducher's Z
map of the race$\times$emotion table (Fig.~\ref{fig:npmiz}, right) shows that the already-rare \emph{disgust} class is almost entirely absent from every non-White group Indian and Southeast Asian. Both reach the floor value $Z=\textbf{-1.00}$, Latino\_Hispanic $\textbf{-0.74}$, Black $\textbf{-0.58}$, while the White group is the only one positively
associated with disgust ($Z=\textbf{+0.28}$). In other words, the training signal for disgust is drawn overwhelmingly from apparent-White faces,
which mechanistically explains both why the baseline abandons disgust and why the residual race gap concentrates there. This is exactly the
kind of localized, actionable finding that motivates \cite{10420507}'s recommendation of Ducher's Z over NPMI. Fig.~\ref{fig:npmiz} contrasts the two metrics on the same table, and
NPMI (left) visibly compresses these strong associations toward zero while Z (right) resolves them across the full $[-1,1]$ range.

\subsection{Class-Level Fairness of the Trained Model}
We evaluate fairness at two levels. At the class level, where our interventions act, Table~\ref{tab:multidataset} separates overall from
macro (balanced) accuracy; the two diverge most on the imbalanced sets, confirming that headline accuracy over-credits the majority classes.
Table~\ref{tab:balance} shows the concrete effect of augmentation plus class-balanced sampling. The worst-served class (disgust) moves from
total failure ($0\%$ recall) to $47$--$61\%$ on FER2013/FERPlus, and the spread of per-class recall narrows correspondingly. While overall
accuracy \emph{rises} and the class-level analogue of the demographic-gap reduction targeted by \cite{10420507}, via the same audit-driven resampling principle. 

\subsection{Demographic Fairness of the Trained Model}
\label{sec:demofairness}
We next apply the fairness protocol to the apparent-demographic proxy labels, reporting for each component the maximum per-group accuracy gap $\Delta A_D$ (\ref{eq:gap}) of the
full EmoGraphNet-L model (Table~\ref{tab:demofairness}). Three findings
are consistent across datasets. First, gender parity is strong and $\Delta A_{\text{gender}}$ is only \textbf{1.3}--\textbf{3.4} percentage
points, i.e.\ the model serves apparent male and female faces almost equally. Second, age and race gaps are substantial and $\Delta A$ of \textbf{13}--\textbf{19} points driven by the representational bias on all three datasets. The oldest
groups (60--69, 70$+$) are the worst served e.g.\ on FERPlus and the 70$+$ group scores \textbf{64.9}\% against \textbf{80.8}\% for the 10--19 roup. Third, and more subtly, the majority racial group is not the best served on FERPlus. The White majority (\textbf{66.9}\% of data)
attains \textbf{71.9}\% accuracy, \emph{below} the Indian (\textbf{77.6}\%) and Black (\textbf{76.5}\%) minorities, while the Middle Eastern group is lowest (\textbf{62.5}\%). Raw frequency therefore does not fully predict
per-group performance expression-specific and image-quality factors also contribute, underscoring why an explicit audit rather than an
assumption that ``more data $=$ better service'' is necessary.

\begin{table}[!t]
\caption{Demographic fairness of EmoGraphNet-L: maximum per-group
accuracy gap $\Delta A_D$ (percentage points) on the test set, over
apparent gender, age, and race (FairFace proxy labels). Smaller is
fairer.}
\label{tab:demofairness}
\centering
\begin{tabular}{lccc}
\toprule
Dataset & $\Delta A$ gender & $\Delta A$ age & $\Delta A$ race \\
\midrule
FER2013     & \textbf{2.7} & \textbf{16.6} & \textbf{18.9} \\
FERPlus     & \textbf{1.3} & \textbf{15.9} & \textbf{15.1} \\
AffectNet-7 & \textbf{3.4} & \textbf{13.2} & \textbf{16.7} \\
\bottomrule
\end{tabular}
\end{table}

These disparities are computed on \emph{apparent} attributes predicted by FairFace, not self-reported identities, and some groups have small test support (e.g.\ apparent Indian $n\!\approx\!156$, 70$+$ $n\!\approx\!134$ on FERPlus), so the corresponding gaps carry higher
sampling variance; we report them as indicative rather than definitive, consistent with the caveats of \cite{10420507}. The value
of the audit is that these gaps are now \emph{measured and reported} as
a deployment artifact of affective robotic arm integration, rather than left unexamined.

\subsubsection{Closing the Gaps with the Group-Balanced Sampler}
\label{sec:demomitig}
\begin{figure}[!t]
\centering
\paperfig{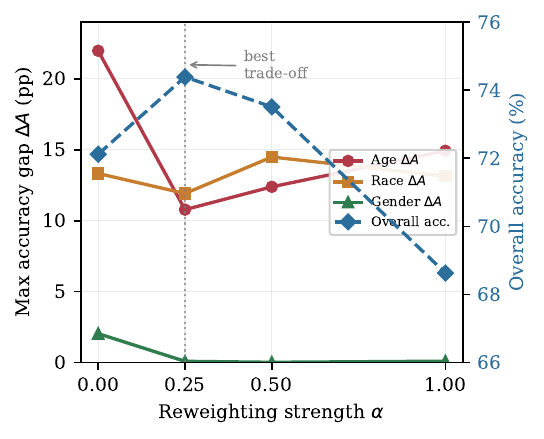}{\columnwidth}{2cm}
\caption{Fairness--accuracy trade-off of the intersectional group-balanced sampler on EmoGraphNet-L (FERPlus) as the reweighting exponent $\alpha$ varies. Left axis: maximum per-group accuracy gap $\Delta A$ for age, race, and gender (lower is fairer); right axis: overall accuracy. $\alpha{=}0.25$ minimizes the age gap and reaches near gender parity while \emph{raising} overall accuracy; $\alpha{=}1$ over-balances and degrades both.}
\label{fig:tradeoff}
\end{figure}

The audit above measures the gaps; we now show that the group-balanced sampler of (\ref{eq:weights}) actively reduces them rather than only flagging them. Using the FairFace proxy labels, we retrain EmoGraphNet-L on FERPlus with the intersectional demographic$\times$emotion sampler and sweep the reweighting exponent $\alpha$ from $0$ (class-only balancing, the configuration audited in Table~\ref{tab:demofairness}) to $1$ (full inverse-frequency group balancing). Table~\ref{tab:demomitig} and Fig.~\ref{fig:tradeoff} report the resulting fairness--accuracy trade-off. A moderate setting, $\alpha{=}0.25$, is clearly preferable: it cuts the age gap from $21.98$ to $10.78$ points (a $51\%$ reduction), drives the gender gap to near-parity ($2.04\!\rightarrow\!0.09$ points), narrows the race gap ($13.33\!\rightarrow\!11.92$ points), \emph{and} improves overall accuracy from $72.12\%$ to $74.39\%$. The sampler is therefore not merely a fairness-for-accuracy trade: at the right strength it improves both. Two honest caveats remain. First, macro (balanced) accuracy dips slightly at $\alpha{=}0.25$ ($64.22\!\rightarrow\!58.95\%$) because reallocating sampling mass toward demographically sparse cells reduces the repetition of the rarest emotion classes, lowering \emph{disgust} recall; the age/gender gains and the overall-accuracy gain come at this measured cost. Second, over-aggressive balancing is counterproductive: $\alpha{=}1$ degrades overall accuracy to $68.63\%$ while reopening the age gap, confirming that the exponent must be tuned rather than pushed to its extreme. The race gap is the most stubborn, consistent with the extreme representational bias surfaced by the audit (several non-White groups have Ducher's $Z\!=\!-1.0$ for \emph{disgust}): balancing the sampler cannot manufacture diversity the training data does not contain, which we state as a data-collection limitation rather than an algorithmic one.

\begin{table}[!t]
\caption{Effect of the intersectional group-balanced sampler on EmoGraphNet-L (FERPlus, test set) as the reweighting exponent $\alpha$ varies. $\alpha{=}0$ is the class-only baseline audited in Table~\ref{tab:demofairness}. $\Delta A$ columns are maximum per-group accuracy gaps (percentage points; smaller is fairer). $\alpha{=}0.25$ is the best trade-off.}
\label{tab:demomitig}
\centering
\begin{tabular}{lccccc}
\toprule
$\alpha$ & Overall & Macro & $\Delta A$ gender & $\Delta A$ age & $\Delta A$ race \\
\midrule
$0$ (class)   & 72.12 & \textbf{64.22} & 2.04 & 21.98 & 13.33 \\
$0.25$        & \textbf{74.39} & 58.95 & 0.09 & \textbf{10.78} & \textbf{11.92} \\
$0.5$         & 73.51 & 59.43 & \textbf{0.02} & 12.39 & 14.49 \\
$1.0$         & 68.63 & 57.99 & 0.10 & 14.93 & 13.14 \\
\bottomrule
\end{tabular}
\end{table}

\subsection{Ablation Study}
Beyond the augmentation/sampling ablation of Table~\ref{tab:balance}, Table~\ref{tab:ablation} isolates the architectural choices on \emph{all three} datasets (EmoGraphNet-L), each toggled independently on the full configuration: (i) Delaunay vs.\ $k$-nearest-neighbor edges, (ii) the multi-scale fusion readout (\ref{eq:fusion}) vs.\ a last-layer readout, and (iii) the full appearance-augmented node features vs.\ landmark coordinates only. To isolate the architecture from the sampling intervention (which is ablated separately in Table~\ref{tab:balance}), these runs use augmentation \emph{without} the class-balanced sampler; overall accuracy is therefore higher, and minority-class recall lower, than the deployed model of Table~\ref{tab:multidataset}. We additionally evaluate a geometry-gated edge-attention variant that adds a learned, geometry-conditioned bias to the attention logits, against an otherwise-identical ungated layer.

One factor dominates on every dataset: removing the local appearance features and keeping only landmark coordinates costs \textbf{7.6}, \textbf{5.5}, and \textbf{6.9} points of overall accuracy (and \textbf{11.1}, \textbf{10.5}, and \textbf{7.8} points of macro accuracy) on FER2013, FERPlus, and AffectNet-7 respectively, confirming that the $9\times9$ appearance patches attached to each node---not geometry alone---carry most of the discriminative signal, and justifying their inclusion despite the added cost. By contrast, the graph topology is second-order: $k$-NN edges match Delaunay to within $0.8$ points on all three datasets. We nonetheless adopt Delaunay triangulation as the default because it yields a planar, parameter-free graph with a fixed, geometrically meaningful topology and no neighborhood-size hyperparameter $k$ to tune, trading a negligible amount of accuracy for reproducibility and interpretability. The multi-scale fusion readout is likewise second-order, contributing between $-0.3$ and $+1.3$ points across the three datasets at negligible parameter cost; we retain it as a lightweight component whose benefit is expected to be more pronounced on cleaner-label data. Finally, the geometry-gated edge-attention variant yields no consistent improvement over its ungated counterpart (mean $+0.01$ overall and $-0.30$ macro across the three datasets) at roughly $1.4\times$ the FLOPs; we therefore do not adopt it in the deployed model and leave edge-conditioned attention as a direction for future work.

\begin{table*}[!t]
\caption{Architectural ablations across all three datasets (EmoGraphNet-L, test set; Overall and Macro accuracy, \%). The middle rows each toggle one choice off the full model; the last two rows evaluate a geometry-gated edge-attention variant against its otherwise-identical ungated layer. To isolate the architecture, these runs omit the class-balanced sampler (ablated separately in Table~\ref{tab:balance}), so absolute accuracies are higher than the deployed model of Table~\ref{tab:multidataset}.}
\label{tab:ablation}
\centering
\begin{tabular}{lcccccc}
\toprule
& \multicolumn{2}{c}{FER2013} & \multicolumn{2}{c}{FERPlus} & \multicolumn{2}{c}{AffectNet-7} \\
\cmidrule(lr){2-3}\cmidrule(lr){4-5}\cmidrule(lr){6-7}
Configuration & Overall & Macro & Overall & Macro & Overall & Macro \\
\midrule
Full model (Delaunay, appearance, fusion) & \textbf{59.18} & 53.92 & \textbf{74.93} & 54.83 & \textbf{59.31} & \textbf{58.37} \\
\;$k$-NN edges instead of Delaunay        & 59.25 & 53.11 & 74.18 & 55.75 & 58.65 & 56.70 \\
\;w/o multi-scale fusion readout          & 58.46 & 52.99 & 75.23 & 56.41 & 58.03 & 56.76 \\
\;Coordinates-only node features          & 51.59 & 42.85 & 69.45 & 44.31 & 52.37 & 50.62 \\
\midrule
\;Geometry-gated edge attention           & 58.90 & 53.00 & 75.28 & 55.90 & 59.31 & 57.44 \\
\;\quad(same layer, gate disabled)        & 58.61 & 52.95 & 75.79 & 56.80 & 59.06 & 57.48 \\
\bottomrule
\end{tabular}
\end{table*}

\subsection{Robotic Arm Case Study}
The trained EmoGraphNet system model is integrated in the speed-adaptation loop (supplementary Algorithm~S1) on a collaborative arm (e.g., Kinova Gen3 Lite as in \cite{10991960}); at $0.73$\,M parameters and $\sim$$12$--$16$\,ms end-to-end latency ($>$60\,fps) it runs
comfortably in real time on commodity hardware. We scope the HRI contribution of this paper to what we measure directly: the real-time compute budget above, which establishes that the perception model fits the closed-loop speed controller on commodity hardware, and the fairness-aware deployment report below, which exposes per-group reliability to integrators. Crucially, the deployment report includes the per-class reliability profile (Table~\ref{tab:multidataset} and the confusion matrix) and the per-group reliability table (Table~\ref{tab:demofairness}), making the system's limitations explicit to integrators and users, for instance, flagging that affective speed adaptation is less reliable for older users than for younger ones. A pre-registered, adequately powered user study (questionnaire on perceived responsiveness, emotional correlation, and comfort, following \cite{10991960}), together with closed-loop per-group responsiveness traces that link this offline audit to in-the-loop behavior, is in progress and is reported as the subject of a dedicated follow-up rather than claimed here.

% =========================================================================
\section{Conclusion}\label{sec:conclusion}
% =========================================================================
We presented EmoGraphNet system model, a landmark-graph neural network system model for facial expression recognition in affective HRI that is efficiency-oriented architectural ideas of hierarchical attention and element-wise multi-scale fusion with the dataset bias measurement framework of Dominguez-Catena \emph{et al.} The graph substrate encodes facial topology explicitly, yielding a compact ($0.73$\,M-parameter), real-time ($>$60\,fps) model that reaches $71.9\%$ on FERPlus, $58.1\%$ on AffectNet-7, and $57.5\%$ on FER2013 at roughly an order of magnitude fewer parameters and FLOPs than efficient-transformer baselines. Folding the bias audit into training via inverse-frequency class-balanced sampling rescues the rarest emotion (disgust) from $0\%$ to $47$--$61\%$ recall while improving overall accuracy, demonstrating the value of treating the audit as a training signal rather than a post hoc report. A FairFace-based demographic audit of the trained model shows near parity across apparent gender ($\Delta A \le \textbf{3.4}$ points) but substantial age and race gaps ($\Delta A$ up to \textbf{18.9} points), with older users consistently the worst-served disparities that our pipeline now measures and surfaces as a deployment artifact rather than leaving unexamined. Acting on this audit, we further show that feeding the demographic labels back into the group-balanced sampler closes much of the gap it reveals: on FERPlus a moderate intersectional reweighting ($\alpha{=}0.25$) halves the apparent-age gap ($21.98\!\rightarrow\!10.78$ points) and reaches near gender parity while \emph{improving} overall accuracy, with the residual race gap attributable to representational bias in the data itself (Section~\ref{sec:demomitig}). Further work includes extending this mitigation to AffectNet-7 and FER2013 and pairing it with targeted data collection to close the residual race gap, temporal graphs for video FER, multimodal fusion with physiological signals, learned graph topology, and a larger-scale user study of fairness-aware affective robot behavior.

% =========================================================================
\bibliographystyle{IEEEtran}
\bibliography{references}

\end{document}